\documentclass[11pt]{article}
\usepackage[margin=1in]{geometry}
\usepackage{cite}
\usepackage{amsmath,amssymb}
\usepackage{booktabs}
\usepackage{graphicx}
\usepackage{url}
\usepackage{tikz}
\usetikzlibrary{arrows.meta,positioning,calc}
\usepackage{authblk}

\usepackage{xcolor}

\newcommand\na[1]{{\color{black}{#1}}}

\graphicspath{{figures/}}

\begin{document}

\title{TokenSpend: Performance--Cost Management for Multi-Model LLM Routing}

\author[1]{Nader Alfares}
\author[2]{Selena M. Kesidis}
\author[1]{George Kesidis}
\author[1]{David J. Miller}
\affil[1]{Pennsylvania State University}
\affil[2]{Georgia Institute of Technology}
\affil[ ]{\texttt{\{nna5040, gik2, djm25\}@psu.edu}, \texttt{skesidis3@gatech.edu}}
\date{}

\maketitle

\begin{abstract}
  The proposed TokenSpend is a performance and cost aware framework for multi-model large language model (LLM) task routing.
  Given a set of models with varying costs and task-solving capabilities, a routing system must select the model that best balances performance and token expenditure.
  Existing routing systems overlook the expected token consumption of individual requests.
  TokenSpend addresses this limitation by predicting the probability that a run resolves and the expected output length from the task category and a pre-call estimate of input length.
  It then selects the model that maximizes a user utility function balancing success probability against token cost.
  We develop two routing approaches: a closed-form linear router and a neural-network router that estimates these quantities in a single forward pass.
  Evaluated on 484 SWE-bench Verified tasks across 34 model candidates for an example user utility setting, the linear router achieves a $9.3\%$ oracle selection rate but with a mean regret of only $17.2\%$, compared to $2.9\%$ and $32.0\%$ for uniform random selection.
  The neural router further improves oracle selection accuracy to $18.8\%$ while reducing mean regret to only $16.6\%$.
\end{abstract}


\section{Introduction}

Applications of Large Language Models (LLMs) are becoming increasingly complex, often requiring multiple models to achieve different outcomes.
Providers of agentic services offer a growing menu of models at different prices. This poses a challenge for operators of such services to select the most appropriate model for a given task.
For example, a software engineering task can be assigned to a model from a menu whose members differ both in price and in whether they can solve the task (and at what quality).
The operator must therefore choose a model that achieves the desired outcome while minimizing the cost.
Gateways such as LiteLLM \cite{litellm} and OpenRouter \cite{openrouter} provide an interface to route task requests to the menu of models, while monitoring the cost of each call. For a given task (request), both gateways first select a model (e.g., \texttt{gpt-4o}, \texttt{claude 3.5 sonnet}), then choose a deployment of that model (e.g., \texttt{azure/gpt-4o}, \texttt{aws/claude 3.5 sonnet}, \texttt{google/gpt-4o}).
The model selection step in OpenRouter is derived by recent platform spending within a price band, while LiteLLM selects models for tasks based on their difficulty tier.
Neither gateway factors in the expected number of output tokens, which is crucial for cost-effective selection since the output price per token is typically much higher than the input price per token.

In this paper, TokenSpend addresses this problem by estimating, before the call, both the probability that the task resolves and the expected output length (in tokens).
It then routes the call to the model that maximizes a user-specified weighted difference between resolve probability and expected total token cost (referred to as the utility). TokenSpend predicts these quantities from the task category and input length using historical data. Expected total token cost is computed from the estimated input length and expected output length under per-token input and output prices shared by the service provider. Different models may consume different numbers of prompt tokens for the same task due to different tokenization schemes, and additional instructions and tool schemas appended by the model's agent. The length of the input prompt, with the overhead added by the agent, is only known after the model has run the task. Hence, the router may observe only a minimal prompt length before selecting a model and may benefit from the extra prompt tokens overhead that a candidate would add for a given task type.

We develop two routers that share this decision rule.
The (least squares) \textbf{linear router} is fit in closed form. The \textbf{neural-network router} is trained to estimate both quantities with one forward pass.
Figure~\ref{fig:system} describes the path, in a block diagram, taken by a request before calling a model. Given a task category and the task input length, the router estimates the overhead added by the agent for every model in the menu. The router, either the linear or the neural router, then selects the model that maximizes the estimated utility. Optionally, local models can be fine-tuned when they fail to resolve based on the successful response by another (e.g., frontier) model that successfully responded \cite{cascade24}.
We evaluate on 484 SWE-bench Verified issues~\cite{SWEBench,openai2024sweverified} and a menu of 34 models.
For each issue, the oracle is the logged model with the highest ground truth utility.
Regret is the gap between oracle and selected ground truth utility, reported as a percentage from the oracle utility.
The neural router selects the oracle model (i.e., the model with the highest utility) on $18.8\%$ of issues and the linear router on $9.3\%$, versus $2.9\%$ under uniform random selection of a model.
For an example utility setting ($\lambda=1$, $\pi_i=10^{-6}$\$/token, $\pi_o=5\times 10^{-6}$\$/token), mean regret is only $16.6\%$ for the neural router and $17.2\%$ for the linear router, versus $32.0\%$ for random selection.

\section{Background and Related Work}

\subsection{LiteLLM and OpenRouter}
Operators serving many models rarely call each provider directly. A gateway in front of the menu exposes one API and records every call's token spend. Before routing, both gateways choose a model and a deployment of it, such as a regional cloud endpoint or another host of the same model. This paper focuses on model selection.

LiteLLM~\cite{litellm} is an operator-hosted proxy. The operator registers each model and each deployment and assigns each model a difficulty tier. On arrival, the proxy classifies the request into a tier and selects the model or (a pool of models) assigned to that tier. By default, the proxy draws uniformly from the pool. The user can also enable adaptive routing, where the proxy samples a model from the pool based on the previous answer's success and the model's difficulty tier~\cite{litellm2026autorouting}. OpenRouter~\cite{openrouter} is a hosted platform with a similar service, on which the operator assigns every request a price band. On arrival, Auto Router~\cite{openrouter2026auto} classifies the request into one of thirty task types and selects the model with the largest share of platform spending on that type over the trailing seven days. Note that both gateways do not factor in the expected number of output tokens consumed by the model.

Both gateways then choose a deployment of the named model. In LiteLLM, the operator configures the routing strategy to a deployment of the selected model. These strategies include an operator-assigned traffic weight, current load (requests in flight), remaining rate-limit headroom, recent latency, or the lowest listed input and output price per token~\cite{litellm2026routing}. OpenRouter, by default, scores each provider on recent traffic, namely effective price, throughput (tokens per second), time to first token, rate-limit errors, and reliability (provider-caused failures, not whether the task resolved), and gives most calls to providers near the best score. The operator can instead sort endpoints by listed price, throughput, or latency~\cite{openrouter2026provider}. Both still compare a price per token, without scaling it by the estimated output length.

\subsection{SWE-bench Verified}

\texttt{SWE-bench} asks whether a model can turn a real Git\-Hub issue into a patch that passes the project's tests~\cite{SWEBench}. \texttt{SWE-bench Verified} is the human-filtered subset of that benchmark, where expert reviewers reduced the original problems to 500 instances by removing underspecified issues and unreliable tests~\cite{openai2024sweverified}. We take the routing tasks from that subset. Resolve labels and token counts come from published agent traces on the Epoch AI leaderboard~\cite{epoch2026sweverified}. Epoch excludes 16 of the 500 issues because they do not run reliably in its infrastructure, and one leaderboard model has no published logs~\cite{epoch2026sweverified}, leaving 484 issues and 34 logged candidates ($484\times 34=16{,}456$ runs).
Some candidates are distinct logged runs of the same underlying model.
Each run is an agent trace: the model produces a patch, the resolve label is whether the project's tests accept it, and the logged tokens are the initial-call input length and the total output length. Every remaining issue has that label and those token counts for every candidate.

OpenAI has stopped reporting SWE-bench Verified as a headline number~\cite{openai2026nosweverified}, noting that published gains can come from training on public solutions. A higher leaderboard resolve rate does not imply that the leader will resolve the current task, nor that its token cost is justified; selection must therefore be made per issue.

SWE-bench Verified is the workload we evaluate, it doesn't limit the scope of the method to only software engineering tasks. The router needs a task category, an input length, a binary success label, and token counts. A gateway that already logs those fields can apply the same decision to other agentic applications.

\subsection{Cost-aware model selection}

Cost-aware selection among API models is already a serving problem.
FrugalGPT \cite{chen2024frugalgpt}
tries cheaper (including local) models first and escalates the task, often to a frontier model, when a reliability score is low.
A successful frontier answer can then be used to refine the local model, as in online cascade learning \cite{cascade24}.
That cascade distills into a local model with under a billion parameters.
For complex code-generation or debugging tasks, the local model is typically larger and still incurs GPU cost: cheaper than a frontier API, but not free.
AutoMix~\cite{aggarwal2024automix} estimates that reliability from the small model's own output, then decides whether to call a larger model. Hybrid LLM and RouteLLM~\cite{ding2024hybridllm,ong2025routellm} train a binary router between a strong model and a weak model, using query features or preference labels. RouterBench~\cite{hu2024routerbench} compares predictive routers, cascades, and rerankers on a large set of precomputed LLM outcomes and treats quality-per-dollar as the object of evaluation.

TokenSpend changes that decision in three ways that matter for a coding-agent gateway. It ranks the full menu on every task, rather than a strong model against a weak one. It names the model before any candidate generates a trace, so it does not inspect an answer and then escalate, and it replaces the model-naming step of the gateways above while leaving the deployment choice with the gateway. The objective at serving time is the utility used in the evaluation: a binary resolve reward minus a token penalty, with regret to a per-task oracle as the system's metric.
\section{Problem Formulation}

\na{Consider an incoming task $t$, belonging to one of five categories denoted $c(t)$, to be routed to a candidate model $m$ from a menu $\mathcal{M}$. For each pair $(t,m)$, let} $S(t,m)\in\{0,1\}$ \na{denote} the benchmark resolve label, $L(t,m)$ is the logged initial-call input \na{(prompt)} length, and $R(t,m)$ is the total output \na{(response)} length in tokens.
\na{Specifically, $L(t,m)$ counts the tokens, under model $m$'s tokenizer, of the task description together with the system instructions and tool schemas added by candidate $m$'s agent; hence,} $L(t,m)$ differs across models and is known only after model $m$ runs on task $t$. \na{At runtime and prior to model selection, the router observes only the category $c(t)$ and a minimal prompt length $L_{\min}(t)$, learned from prior tasks of the same category $c(t)$. The router estimates the prompt length $\widehat{L}(t,m)$ by adding a model-specific overhead $\widehat{\mathrm{oh}}(c(t),m)$, fitted on prior tasks of the same category $c(t)$.} Hence, the estimated prompt length $\widehat{L}(t,m)$ is
\begin{equation}
  \label{eq:adjusted-input}
  \widehat{L}(t,m) = L_{\min}(t) + \widehat{\mathrm{oh}}(c(t),m).
\end{equation}
The linear router estimates $\widehat{L}(t,m)$ and uses it as the input-token term in the cost.
The neural router receives the same $\widehat{L}(t,m)$ as its length feature for candidate $m$ and in its cost term, so the two routers see identical pre-call inputs and differ only in how they form $\widehat{P}$ and $\widehat{R}$.
\na{To verify the benefit of this overhead adjustment,} a min-only ablation scores every candidate at $L_{\min}(t)$ with $\widehat{\mathrm{oh}}\equiv 0$, reported in Section~\ref{sec:policies}. 

Ground-truth utilities are evaluated using the observed resolve outcome $S(t,m)$ and the observed output token count (response length) $R(t,m)$,
\begin{equation}
  \label{eq:actual-utility}
  U(t,m) = S(t,m) - \lambda\bigl(\pi_i L(t,m) + \pi_o R(t,m)\bigr)\na{,}
\end{equation}
where \na{$\pi_i$ and $\pi_o$ denote the per-token input and output prices, respectively, and} $\lambda>0$ weighs token cost against resolving the task.
\na{Because $S(t,m)$, $L(t,m)$, and $R(t,m)$ are unobserved prior to invocation, the router maximizes expected utility by replacing each term with a prediction available before the call,}
\begin{equation}
  \label{eq:estimated-utility}
  \begin{split}
    \widehat{U}(t,m)
    &= \widehat{P}\bigl(S{=}1 \mid \widehat{L}(t,m), c(t), m\bigr) \\
    &\quad - \lambda\bigl(\pi_i \widehat{L}(t,m) + \pi_o \widehat{R}(t,m)\bigr).
  \end{split}
\end{equation}
These estimates depend on $\widehat{L}(t,m)$, the category $c(t)$, and the candidate $m$.
The deployed choice and the oracle choice on a task are\na{, respectively,}
\begin{align}
  \widehat{m}(t)&=\arg\max_m \widehat{U}(t,m), \\
  m^\star(t)&=\arg\max_m U(t,m).
  \label{eq:oracle-model}
\end{align}
\na{Because multiple candidates may resolve task $t$ at comparable token cost, we evaluate routing not only by exact oracle recovery (whether $\widehat{m}(t)=m^\star(t)$), but also via utility regret,}
\begin{equation}
\label{eq:utilRegret}
U(t,m^\star)-U(t,\widehat{m}) ~~\geq 0.
\end{equation}
Throughout, $\lambda=1$, $\pi_i=10^{-6}$, and $\pi_o=5\times 10^{-6}$ \na{(with sensitivity to $\lambda$ evaluated in Section~\ref{sec:policies}); these} coefficients set the exchange rate between a resolved task and a token.
The ratio $\pi_o/\pi_i=5$ and the levels $\$1$ and $\$5$ per million tokens \na{(MTok)} are the published list price of Claude Haiku~4.5. Across Anthropic's Claude models, output tokens cost five times the base input-token price~\cite{anthropic2026pricing}\na{, reflecting the higher operational cost of autoregressive decoding relative to prompt processing. Holding $(\pi_i,\pi_o)$ shared across all candidates serves as a control in this study, isolating intrinsic resolve-versus-length trade-offs from provider-specific list prices.}

\section{Method}
\label{sec:method}

\begin{figure}[t]
  \centering
  \scalebox{0.8}{
  \begin{tikzpicture}[
      font=\footnotesize,
      lab/.style={inner sep=1.5pt, align=center},
      stage/.style={draw, line width=0.8pt, rounded corners=1.3pt, align=center,
                    inner sep=3.4pt, outer sep=0pt,
                    minimum width=40mm, minimum height=11.4mm, fill=black!8},
      arr/.style={-{Latex[length=1.7mm,width=1.45mm]},
                  line width=0.8pt, line cap=round, line join=round},
      wire/.style={line width=0.8pt, line cap=round, line join=round}
    ]
    \node[lab, anchor=south] (lmin) at (-1.38,0) {$L_{\min}(t)$};
    \node[lab, anchor=south] (mdl)  at ( 0.00,0) {$m$};
    \node[lab, anchor=south] (cat)  at ( 1.28,0) {$c(t)$};

    \node[stage, anchor=north] (lin)    at (0,-0.72) {Linear\\[0.8pt] overhead};
    \node[stage, anchor=north] (router) at (0,-3.22) {Router\\[0.8pt] linear or neural};
    \node[stage, anchor=north] (sel)    at (0,-5.92)
      {Utility\\[0.8pt] $\widehat{m}(t)=\arg\max_m\widehat{U}$};

    \draw[arr] (lmin.south) -- (lin.north -| lmin.south);
    \draw[arr] (mdl.south)  -- (lin.north -| mdl.south);
    \draw[arr] (cat.south)  -- (lin.north -| cat.south);

    \draw[arr] (lin.south) -- coordinate[pos=0.30] (lmid)
                            coordinate[pos=0.64] (lbranch) (router.north);
    \node[lab, left=8pt] at (lmid) {$\widehat{L}(t,m)$};
    \fill (lbranch) circle[radius=1.35pt];

    \node[lab, anchor=east] (bypass) at ([xshift=-9.5mm]router.west) {$c(t),\; m$};
    \draw[arr] (bypass.east) -- (router.west);

    \draw[arr] ([xshift=-4.2mm]router.south) -- ([xshift=-4.2mm]sel.north)
      node[midway, left=4pt, lab] {$\widehat{P}(S{=}1)$};
    \draw[arr] ([xshift= 4.2mm]router.south) -- ([xshift= 4.2mm]sel.north)
      node[midway, right=4pt, lab] {$\widehat{R}$};

    \path (lbranch -| sel.east) ++(4.6mm,0) coordinate (rcorner);
    \path (sel.east) ++(4.6mm,0) coordinate (rdown);
    \draw[wire] (lbranch) -- (rcorner) -- (rdown);
    \draw[arr] (rdown) -- (sel.east);
    \node[lab, anchor=south west] at ([xshift=3.2mm,yshift=1.8mm]rdown) {$\widehat{L}$};
  \end{tikzpicture}
  }
  \caption{Pre-call routing for one candidate.
  The linear overhead maps the task length to $\widehat{L}(t,m)=L_{\min}(t)+\widehat{\mathrm{oh}}(c(t),m)$.
  The router, closed-form linear or neural, reads that length with $c(t)$ and $m$, and emits $\widehat{P}(S{=}1)$ and $\widehat{R}$.
  The call maximizes $\widehat{U}=\widehat{P}(S{=}1)-\lambda(\pi_i\widehat{L}+\pi_o\widehat{R})$, reusing $\widehat{L}$ in the token cost.
  $\lambda$, $\pi_i$, and $\pi_o$ are the constants in Eq.~\eqref{eq:estimated-utility}.}
  \label{fig:system}
\end{figure}
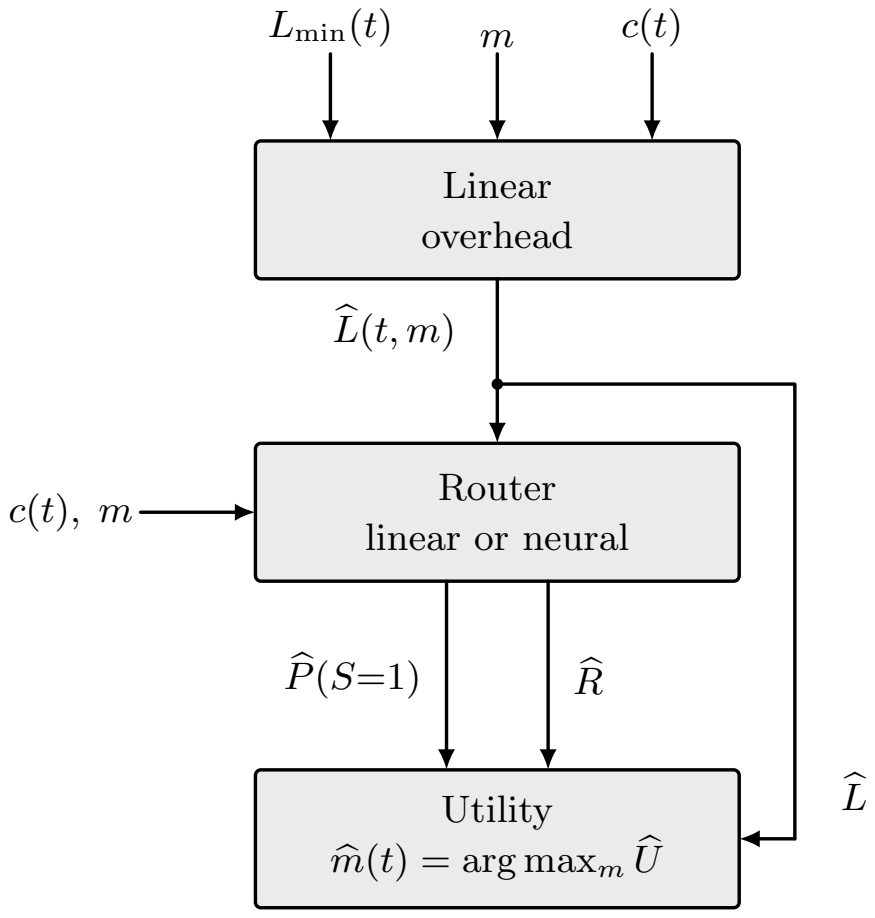

Figure~\ref{fig:system} shows the pre-call path, run once per candidate and then reduced by a single argmax. Both routers share the category--model overhead $\widehat{\mathrm{oh}}(c(t),m)$ that forms $\widehat{L}(t,m)$ via Eq.~\eqref{eq:adjusted-input}.
Each router reads $\widehat{L}(t,m)$, $c(t)$, and $m$, returns $\widehat{P}$ and $\widehat{R}$, and selects $\arg\max_m \widehat{U}(t,m)$ under Eq.~\eqref{eq:estimated-utility}.
The routers differ only in how they form $\widehat{P}$ and $\widehat{R}$.

\subsection{Dataset and split}

The corpus has 484 tasks, 35 models. One model that appears on the corresponding public leaderboard has no published logs here. Hence, our dataset consists of $484\times 34=16{,}456$ traces. Using \textit{gpt-5.4}, we classify the tasks into five categories: data and algorithmic correctness (139), behavior and state correctness (108), runtime robustness (98), integration and maintenance (72), and feature or API evolution (67).
Resolve rates and prompt-length distributions differ across categories, which is why both routers condition on category.
Evaluation is grouped 8-fold cross-validation.
Tasks are shuffled with seed 42 and partitioned into folds of 61, 61, 61, 61, 60, 60, 60, and 60 tasks.
Every trace of a task stays in one fold.
Parameters for fold $k$ are fit on the other seven folds and applied to the held-out tasks.
The same partition is used for the linear router, the hyperparameter search, and the neural router.
Held-out prediction metrics pool all 16{,}456 traces.
Routing metrics select the model based on equation \eqref{eq:oracle-model} on each of the 484 tasks.

\subsection{Linear router}

On each training fold, the router stores four kinds of parameters. The success prior $P(S{=}1\mid c(t),m)$ is the training resolve rate in that category--model cell.
The length likelihood $f(L\mid S=s,c(t),m)$ is based on a Gaussian fit on the logged per-model full initial-call input lengths $L(t,m)$ of training traces with resolve outcome $s\in\{0,1\}$ (failure or success).
$L_{\min}$ is only used at test time through the estimate $\widehat{L}$ by Eq.~\eqref{eq:adjusted-input}.
The normalized posterior is computed in log space,
\begin{equation}
  \label{eq:posterior}
  \widehat{P}(S{=}1\mid \widehat{L},c(t),m)
  = \frac{P_1 f_1}{P_1 f_1 + P_0 f_0},
\end{equation}
where $P_{\rm s}=P(S{=}s\mid c(t),m)$ and $f_{\rm s}=f(\widehat{L}\mid S{=}s,c(t),m)$.
The overhead in Eq.~\eqref{eq:adjusted-input} is the gap, on training tasks of category $c(t)$, between a model's mean logged input length $\mathbb{E}[L(t,m)\mid c(t)]$ and the mean of the per-task minimum $L_{\min}(t)$:
\begin{equation}
  \widehat{\mathrm{oh}}(c(t),m)
  = \mathbb{E}[L(t,m)\mid c(t)] - \mathbb{E}[L_{\min}(t)\mid c(t)].
\end{equation}
Both terms are means over training tasks, and the second mean is of per-task minima, not a substitute for the model's own mean input length.
Response length is a pooled linear regression at $(c(t),m)$, fit on $(L, R)$ without conditioning on success, and evaluated at $\widehat{L}$:
\begin{equation}
  \label{eq:response}
  \begin{split}
    \widehat{R}\bigl(\widehat{L}\mid c(t), m\bigr)
    &= \max\Biggl\{0,\; \mu_{R\mid c,m} \\
    &\quad + \frac{\mathrm{Cov}(R, L \mid c(t), m)}{\mathrm{Var}(L \mid c(t), m)}
      \bigl(\widehat{L} - \mu_{L\mid c,m}\bigr)
    \Biggr\},
  \end{split}
\end{equation}
where $\mu_{R\mid c,m}=\mathbb{E}[R\mid c(t),m]$ and $\mu_{L\mid c,m}=\mathbb{E}[L\mid c(t),m]$ are the cell means on training tasks.
The selected model maximizes Eq.~\eqref{eq:estimated-utility}, the last block of Figure~\ref{fig:system}.

\subsection{Neural router}

We next ask whether a learned model with the same pre-call inputs and the same decision rule routes better.
Its input for task $t$ and candidate $m$ is the task category and that candidate's estimated input length from Eq.~\eqref{eq:adjusted-input}:
\begin{equation}
  \label{eq:nn-features}
  x(t,m) = \bigl[\mathrm{onehot}(c(t)),\; z(\widehat{L}(t,m))\bigr] \in \mathbb{R}^{6},
\end{equation}
where $z$ standardizes length with the mean and variance of the training-fold $\widehat{L}$ values only.
The overhead $\widehat{\mathrm{oh}}(c(t),m)$ portion of $\widehat{L}(t,m)$ is the same fold-local estimate the linear router uses, so the network sees the model-specific prompt lengths present in the logs rather than one length per task.
A shared stem maps $x(t,m)$ to 64 units (linear, batch norm, ReLU, dropout).
\na{From this representation, separate success and token branches (each a 32-unit
layer with batch norm and ReLU) concatenate the category one-hot and project to
query vectors $u_{\rm s}(x),\,u_{\rm r}(x)\in\mathbb{R}^{16}$.
Let $E_{\rm s},E_{\rm r}\in\mathbb{R}^{34\times 16}$ be learned embedding matrices with one
row per candidate; candidate $m$ is scored by the inner products
$u_{\rm s}(x)^\top e_{{\rm s},m}$ and $u_{\rm r}(x)^\top e_{{\rm r},m}$:}
\begin{align}
  &\widehat{P}_m\bigl(S{=}1 \mid x(t,m)\bigr) \nonumber \\
  &\quad = \sigma\bigl(u_{\rm s}(x(t,m))^\top e_{{\rm s},m} + b_{{\rm s},m}\bigr), \\[2pt]
  &\widehat{R}_m\bigl(x(t,m)\bigr) \nonumber \\
  &\quad = \tau\,\mathrm{Softplus}\bigl(u_{\rm r}(x(t,m))^\top e_{{\rm r},m} + b_{{\rm r},m}\bigr),
\end{align}
with token scale $\tau=10^{4}$, which is learned along with the other parameters of the neural router. The stem, branches, and projections are shared across candidates; the 34 feature rows of one task are processed as a batch, so one pass still scores the whole menu.
The network has 7{,}236 parameters and is the neural instance of the router in Figure~\ref{fig:system}.
Its feature vector is $\widehat{L}(t,m)$ together with $c(t)$, and the candidate $m$ selects the embedding row.
The utility argmax is outside the network and is the same rule the linear router uses, with that same per-candidate $\widehat{L}(t,m)$ in Eq.~\eqref{eq:estimated-utility}.
Ground truth utility still uses each model's own logged $L(t,m)$ and $R(t,m)$, and the oracle is identical to the linear router's oracle.

Training minimizes token L1, binary cross-entropy, and a ListNet term \cite{cao2007listnet} that matches the softmax of estimated utilities to the softmax of ground truth utilities inside each training task:
\begin{align}
  \label{eq:nn-loss}
  \mathcal{L}
  &= \na{w_{\rm r}\,\mathrm{L1}\!\left(\widehat{R}, R\right)}
    + \mathrm{BCE}(\widehat{P}, S) \nonumber \\
  &\quad + w_{\mathrm{rank}}\,
    \mathrm{KL}\!\bigl(
      \mathrm{softmax}(U/T)\,\|\,\mathrm{softmax}(\widehat{U}/T)
    \bigr).
\end{align}
We use $w_{\rm r}=1.92\times 10^{-4}$, $w_{\mathrm{rank}}=1$, and temperature $T=0.1$.
Missing cells are masked.
Probabilities are clipped to $[10^{-6}, 1-10^{-6}]$ before the logarithm.
Optimization is full-batch Adam for 595 epochs, learning rate $1.83\times 10^{-4}$, weight decay $1.78\times 10^{-6}$, and dropout $0.105$.
All eight folds together take under a minute on CPU. Those settings come from a 40-trial Optuna\cite{akiba2019optuna} search  over learning rate, epochs, weight decay, dropout, stem and branch widths, and $w_{\rm r}$, run on the factorized architecture with the per-candidate input of Eq.~\eqref{eq:nn-features} and maximizing held-out mean ground truth utility.

\section{Evaluation}

\subsection{Protocol}

Every number below is computed on held-out folds only.
\na{Input-length metrics compare the shared overhead $\widehat{L}$ with logged $L$ using Mean Absolute Error (MAE), Root Mean Squared Error (RMSE), and the coefficient of determination $R^2$ (measures the variance in the true responses).
Success metrics treat each of the $16{,}456$ traces as a classification example and report the area under the Receiver Operating Characteristic curve (ROC-AUC), Expected Calibration Error (ECE)~\cite{guo2017calibration}, and log loss.
Response-length metrics compare $\widehat{R}$ with logged response tokens using the same MAE, RMSE, and $R^2$.}
Routing metrics compare policies on 484 tasks under $\widehat{L}(t,m)$ and under $L_{\min}(t)$.
Exact recovery is the fraction of tasks on which the router selects the oracle model.
Regret, defined in Eq.~\eqref{eq:utilRegret}, is reported as a percentage of the resolve term in Eq.~\eqref{eq:actual-utility}, which equals $1$.
Success and penalty are the selected model's mean resolve rate and mean ground-truth token penalty $\lambda(\pi_i L+\pi_o R)$.

\subsection{Predicting success and length}
\label{sec:pred-metrics}

\begin{table}[t]
  \centering
  \caption{\na{Held-out success and response-length prediction on $16{,}456$ traces.}}
  \label{tab:success-output}
  \scriptsize
  \setlength{\tabcolsep}{3pt}
  \begin{tabular}{@{}lcccccc@{}}
    \toprule
    & \multicolumn{3}{c}{\na{Success $\widehat{P}$}} &
      \multicolumn{3}{c@{}}{\na{Response length $\widehat{R}$}} \\
    \cmidrule(lr){2-4}\cmidrule(l){5-7}
    \na{Method} & \na{ROC-AUC} & \na{ECE} & \na{Log loss} &
      \na{MAE} & \na{RMSE} & \na{$R^2$} \\
    \midrule
    \na{Prior-only} & \na{0.607} & \na{0.017} & \na{0.587} &
      \na{---} & \na{---} & \na{---} \\
    \na{Linear} & \na{0.578} & \na{0.056} & \na{0.620} &
      \na{16{,}493} & \na{33{,}262} & \na{0.210} \\
    \na{Neural} & \na{0.573} & \na{0.014} & \na{0.597} &
      \na{14{,}947} & \na{35{,}312} & \na{0.110} \\
    \bottomrule
  \end{tabular}\\[1pt]
  \raggedright
  \na{MAE and RMSE are in tokens.
  Prior-only is the linear category--model resolve-rate prior (no length feature); dashes mark unused $\widehat{R}$ columns.}
\end{table}

\na{On the $16{,}456$ held-out traces, the shared overhead estimate $\widehat{L}$ fits logged $L$ closely (MAE $328$ tokens, RMSE $615$, $R^2{=}0.901$).
Table~\ref{tab:success-output} compares success and response length predictors before routing. Including the length feature lowers the AUCs, relative to Prior-only in Table~\ref{tab:success-output}, but improves the selection of the best model (describe later in Section~\ref{sec:policies}). In terms of response length $\widehat{R}$, the logged response lengths have mean $23{,}036$ tokens but are heavy-tailed (median $12{,}156$; a few runs exceed $10^{5}$); resulting in higher RMSE (almost twice) than MAE in Table~\ref{tab:success-output}. The neural router has lower MAE than the linear predictor (i.e., better prediction for typical traces). Conversely, the linear predictor has lower RMSE and higher $R^2$ (i.e., better prediction for long traces). At $\pi_o{=}5{\times}10^{-6}$\ and $\pi_i{=}10^{-6}$\ (\$/token), the Table~\ref{tab:success-output} response $\widehat{R}$ MAE ($\sim\!1.5{\times}10^{4}$) costs about $0.08$ in utility $U$, vs.\ $\sim\!3{\times}10^{-4}$ for the $\widehat{L}$ MAE above. Among the length errors in $\widehat{U}$, the utility impact is almost all from $\widehat{R}$.}

\subsection{Routing policies}
\label{sec:policies}

\begin{figure}[t]
  \centering
  \includegraphics[width=0.9\columnwidth]{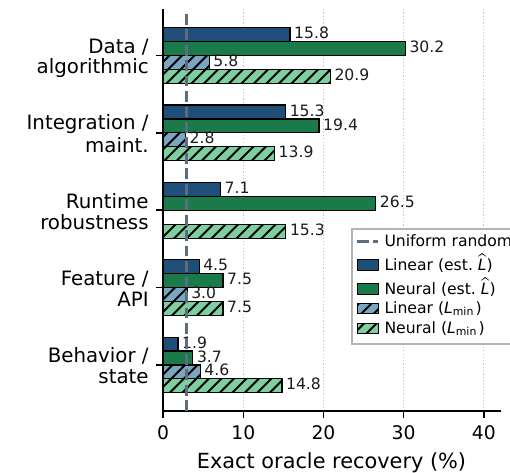}
  \vspace{-3mm}
  \caption{Exact recovery of the per-task oracle model by task category. Hatched bars use the task-min length $L_{\min}(t)$; solid bars use estimated $\widehat{L}(t,m)$. The dashed line is uniform random ($2.9\%$ in every category). Bar labels are percentages.}
  \label{fig:policy-select}
\end{figure}

\begin{figure}[t]
  \centering
  \includegraphics[width=0.8\columnwidth]{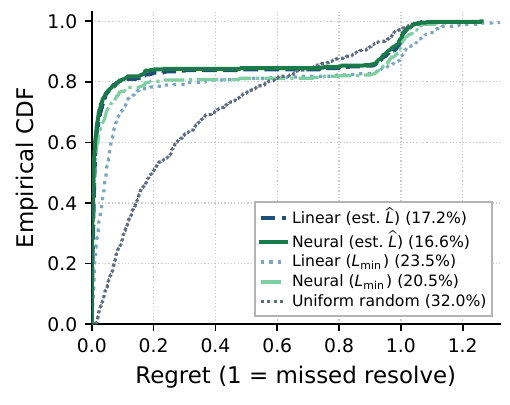}
  \vspace{-3mm}
  \caption{Empirical CDF of utility regret to the per-task oracle. Legend values are the mean regrets as percentages.}
  \label{fig:policy-regret}
\end{figure}

\begin{figure}[t]
  \centering
  \includegraphics[width=0.8\columnwidth]{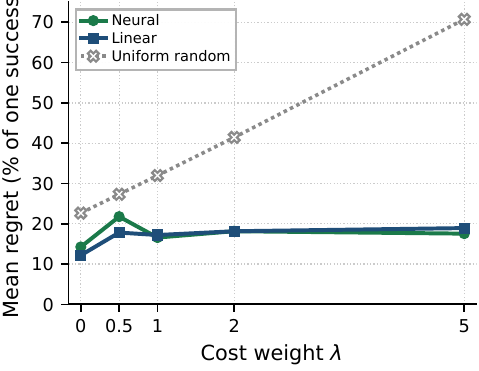}
  \vspace{-3mm}
  \caption{Mean utility regret versus the shared cost weight $\lambda$ ($\pi_i$ and $\pi_o$ fixed). Router and per-task oracle selections are recomputed at each $\lambda$.}
  \label{fig:lambda-regret}
\end{figure}

Figure~\ref{fig:policy-select} and Table~\ref{tab:policies} compare the linear router, the neural router, and uniform random selection.
Under estimated $\widehat{L}(t,m)$, the neural router recovers the oracle on $18.8\%$ of tasks and the linear router on $9.3\%$, versus $2.9\%$ for uniform random.
Scoring every candidate at $L_{\min}(t)$ drops neural exact recovery to $15.5\%$ and linear exact recovery to $3.5\%$.
The linear Gaussian is evaluated far below the per-model $L$ it was fit on, so the min-only drop is larger for the linear router.
Figure~\ref{fig:policy-regret} reports the regret distribution.
Under $\widehat{L}$, mean regret for the neural router is $16.6\%$ and $17.2\%$ for the linear router, against $32.0\%$ for uniform random.
Mean regret is driven by a minority of tasks on which the selected model fails and the oracle succeeds.
Figure~\ref{fig:lambda-regret} reports sensitivity of mean regret to the shared cost weight $\lambda$, with $\pi_i$ and $\pi_o$ held fixed; both the router $\arg\max$ and the per-task oracle are recomputed at each value.
Mean regret rises only mildly for the routers: at $\lambda{=}0$ (success only), $14.3\%$ for neural and $12.2\%$ for linear; at the default $\lambda{=}1$, $16.6\%$ and $17.2\%$; at $\lambda{=}5$, $17.6\%$ and $18.9\%$.
Uniform random is more sensitive ($22.7\%$, $32.0\%$, $70.7\%$ at the same three settings), because its expected token penalty grows without a compensating change in which model is drawn.
Across this range both routers remain below random, and at the default setting neural retains the lowest mean regret.

\begin{table}[t]
  \centering
  \caption{Headline routing comparison on 484 tasks.}
  \label{tab:policies}
  \scriptsize
  \setlength{\tabcolsep}{3pt}
  \begin{tabular}{@{}lrrrrr@{}}
    \toprule
    Method & Exact & Mean & Median & Success & Penalty \\
    \midrule
    Neural $\widehat{L}$ & 18.8\% & 16.6 & 0.60 & 0.777 & 0.033 \\
    Linear $\widehat{L}$ & 9.3\% & 17.2 & 0.87 & 0.771 & 0.034 \\
    Neural $L_{\min}$ & 15.5\% & 20.5 & 0.81 & 0.742 & 0.037 \\
    Linear $L_{\min}$ & 3.5\% & 23.5 & 4.72 & 0.750 & 0.076 \\
    Uniform random & 2.9\% & 32.0 & 19.7 & 0.707 & 0.118 \\
    \bottomrule
  \end{tabular}\\[1pt]
  \raggedright
  Exact is oracle recovery.
  Mean/median regrets are percentages.
  Success and penalty are means; penalty is $\lambda(\pi_i L+\pi_o R)$.
\end{table}

\subsection{Where the oracle gap comes from}
\label{sec:gap}

Replacing one side of the utility with its logged value and reranking isolates which estimate carries the oracle gap.
These variants are diagnostics.
They use information the router will not have at serving time.
Ranking with estimated success and actual token cost yields mean ground-truth utility $0.727$ and regret $18.2\%$, close to the full linear router (mean ground-truth utility $0.737$, regret $17.2\%$).
Ranking with actual success and estimated token cost yields mean ground-truth utility $0.904$ and regret $0.6\%$, against the oracle utility $0.909$ and regret $0$.
Once the router knows which models resolve the task, even a rough length model picks nearly the right candidate.
The oracle itself succeeds more often than the model selected by the linear router ($93.4\%$ versus $77.1\%$) and pays a slightly smaller penalty ($0.025$ versus $0.034$).
The gap is a success gap.
Token-cost error is visible in the response metrics and is small in the routing metric.
Under the min-only protocol the same diagnostics give $0.674$ for the full linear router, $0.681$ for estimated success plus actual cost, and $0.871$ for actual success plus estimated cost.
The residual is still a success gap, but the length term is no longer nearly free.

\section{Limitations}

Token prices are held uniform across models in this study; a gateway that pays each provider's list price would therefore induce a different ranking.
Rescaling the shared penalty, reported in Figure~\ref{fig:lambda-regret}, keeps mean regret for both routers in a narrow band from $\lambda{=}0$ to $\lambda{=}5$.
A gateway without per-model input logs can fall back to scoring every candidate at $L_{\min}$.
As Table~\ref{tab:policies} shows, this reduces exact recovery, especially for the linear router, whose Gaussian success model was fit on much longer per-model lengths.
Moreover, $L_{\min}$ itself is still the minimum of logged first-call lengths, not a length obtained by independently tokenizing the prompt.

The study uses completed traces rather than a live router. It does not model queueing or timeouts, and it does not update as new model versions appear.
A completely new model, or a newly refined local model after distillation, has little or no $(t,m)$ history.
The neural router would then need an untrained embedding row, and $\arg\max$ of the current $\widehat{U}$ will under-sample a new candidate that is actually better.
A production gateway would therefore select such models with a positive probability that decays as their historical record grows, for example $\varepsilon$-greedy or Thompson sampling (LiteLLM already uses the latter inside a difficulty tier).
We do not evaluate that exploration schedule, and folds are random partitions of one corpus rather than a later time window.

The neural router's length feature is the same estimated $\widehat{L}(t,m)$ the linear router uses, so a mismatch between estimated and ground-truth per-model prompt length affects both routers alike.
Repository text, issue text, and historical model--repository outcomes remain unused; as the success ablation indicates, those signals are where the oracle gap sits.

\section{Conclusion}

In this work we proposed TokenSpend, a framework that routes task requests to LLM models, from a menu of candidates, maximizing a user utility that balances successful resolve probability against expected token cost.
A closed-form linear router and a neural router both estimate success probability and response length, given the task
category and a pre-call input-length estimate that accounts for model-specific agent overhead for prompt engineering. On 484 SWE-bench Verified tasks and 34 logged candidate models, the router significantly improves exact selection of the best model and mean regret over uniform random selection. The neural router recovers the per-task oracle on $18.8\%$ of tasks but with low mean regret $16.6\%$, and the linear router on $9.3\%$ with mean regret $17.2\%$, against $2.9\%$ and $32.0\%$ under uniformly random model selection.
Future work includes incorporating richer pre-call features (e.g., including contexts from the issue or repository text) to tighten the success estimate, evaluating exploration of new models as their historical logs grow. In principle, the same pre-call approach can target other logged call attributes (e.g., response time) with success and token cost. In addition, we plan to explore using the router in applications other than resolving coding-agent tasks (e.g., support tickets, document processing, or moderation).

\bibliographystyle{plain}

\end{document}